\documentclass[conference]{IEEEtran}
\IEEEoverridecommandlockouts
\usepackage{cite}
\usepackage{amsmath,amssymb,amsfonts}
\usepackage{algorithmic}
\usepackage{graphicx}
\usepackage{textcomp}
\usepackage{xcolor}
\usepackage{todonotes}
\usepackage{url}
\def\BibTeX{{\rm B\kern-.05em{\sc i\kern-.025em b}\kern-.08em
    T\kern-.1667em\lower.7ex\hbox{E}\kern-.125emX}}

\begin{document}

\title{ChipByChip- Design Study of an Adaptable Automated Sorting System\\

\thanks{This research was co-funded by the European Union (European Regional Development Fund – ERDF) and the State of Lower Saxony (NBank) under grant number ZW 3- 87074350 .\\
P. Golke, M. Lindwedel, M. Linke, and M. Zarna are the principal contributors; A. Rausch is the senior author; the remaining authors are listed alphabetically by surname and contributed equally.\\
*Corresponding author}
}

\author{
1\textsuperscript{st} Paul Golke,
2\textsuperscript{nd} Marcel Lindwedel,
3\textsuperscript{rd} Maximilian Linke,
4\textsuperscript{th} Maximilian Zarna, 
5\textsuperscript{th} Mohammed Fahad Ali,\\ 
6\textsuperscript{th} Dominique Briechle\textsuperscript{*}, 
7\textsuperscript{th} Marit Briechle-Mathiszig,
8\textsuperscript{th} Tobias Geger, 
9\textsuperscript{th} Imama Hafeez,
10\textsuperscript{th} Andreas Rausch% 

\\[0.5em]
\textit{Institute for Software and Systems Engineering} \\
\textit{Clausthal University of Technology} \\
Clausthal-Zellerfeld, Germany \\
0009-0006-8578-5872, 0009-0003-8913-7723, 0009-0006-5112-5112, 0009-0001-2014-0786,\\ 0009-0000-5048-2173, 0009-0000-2610-3399\textsuperscript{*}, 0009-0003-8571-4212,\\ 0009-0004-4469-534X, 0009-0009-6907-3834, 0000-0002-6850-6409
}

%~\\
%\and
%\IEEEauthorblockN{2\textsuperscript{nd} Given Name Surname*}
%*Corresponding author
%~\\
%\and
%~\\
%\and
%City, Country \\s

%\and

%\and
%\IEEEauthorblockN{6\textsuperscript{th} Maximilian Zarna}
%\IEEEauthorblockA{\textit{Institute for Software and Systems Engineering} \\
%\textit{TU Clausthal}\\
%Goslar, Germany \\
%maximilian.zarna@tu-clausthal.de}
%}

\maketitle

\begin{abstract}
Maintaining the condition of products requires, besides the proper service and an actor capable of carrying it out, the corresponding spare part. However, over the duration of years or even decades, the cost of storing spare parts can rise significantly. Companies, therefore, tend to reduce repair guarantees and spare part storage duration to a minimum. This can lead to critical bottlenecks and outages in systemically important systems and machines and, as a result, to high costs due to production and process downtime. A potential source for out-of-production components can be electronic waste streams in recycling facilities. However, nowadays such processes are human-operated and therefore costly and time-consuming. In the scope of the paper, we present a system concept for identifying and sorting high-value components by combining different technologies and show the system's application through the sorting example of integrated circuits.

%This document is a model and instructions for \LaTeX.
%This and the IEEEtran.cls file define the components of your paper [title, text, heads, etc.]. *CRITICAL: Do Not Use Symbols, Special Characters, Footnotes, 
%or Math in Paper Title or Abstract.
\end{abstract}


\section{Introduction (Dominique)}
Maintaining a product is the key feature in order to prolong its lifecycle and extend its usability. Therefore, proper service and the availability of suitable spare parts are elemental requirements to enable maintenance from the beginning. 

However, since product lifecycles are normally planned to be rather short, companies in general tend to only continue producing compatible spare parts for several years after the product is taken from the market. Even companies which are offering maintenance services will not store them for a duration of more than several years, since keeping spare parts for a long duration is costly because of warehousing \cite{Schuh}. 

In recent years, the necessity for spare parts of products and machines that haven't been manufactured for a long time has become pressing. Especially outdated and specialized electronic components, like printed circuit boards (PCBs) and surface-mounted devices (SMDs) such as integrated circuits (ICs), can become a highly sought-after good. 

One of the more prominent examples is the case of the Intel 8086 chips searched for by the National Space Agency (NASA) to maintain the diagnostic tool for the booster rockets of the Space Shuttle \cite{NASAchecks}. Although in similar use-cases the specific part could be reengineered \cite{Rochester}, this is still way more costly than using already manufactured spare parts and takes a certain amount of time, which is normally limited. In the case of the NASA example, the missing chip could've delayed the mission by far and is therefore a fitting example highlighting the necessity of short resupply cycles for spare parts. However, the rate of success in this case is highly dependent on the market's supply. 

A viable source for such parts can be, besides saved components, discarded products of older generations, which are still delivered in masses to recycling facilities. However, finding these literal "gold nuggets" is time-consuming, costly, and difficult to scale because of the reliance on manual labour \cite{Oke}. 

With new tools in the field of artificial intelligence (AI) and automation at hand, systems can be designed that enable the automated search and sorting of those components, bridging the gap between costly retrieval operations and new production of components. Although robotics and AI have developed rapidly over the last ten years, the adaptive, fast, and stable sorting of components is still challenging. Especially for the search for such "gold nuggets", systems have to be highly adaptive and need to be open to fast adjustments to ensure the immediate integration of the requested item in the search queue. 

In the scope of the paper, we introduce a system concept for the automated sorting of high-value electronic components,  highlighting its application through a scenario featuring IC sorting, and present the preliminary results of the perception pipeline of a first prototype system. We have combined different approaches in the pipeline to enable both the detection, localization, and identification of the incoming components while allowing the rapid adjustment of the system to new search missions. 

This paper is structured into the following sections: In Section \ref{sec: Relatedwork}, an overview of the Related Work is described, focusing both on the object recognition of different components and the automation of the sorting process. Followed by Section \ref{sec: Scenario}, an overview of the application scenario is given, highlighting its challenges and boundary conditions. The system itself is described in Section \ref{sec: System}, featuring a detailed view of the hardware system, the software architecture, the trained perception pipeline, and the movement of the robots themselves. An overview of the system's limitations is presented in Section \ref{sec: Discussion}. The paper closes with Section \ref{sec: Conclusion}, summarizing its content and highlighting the future research focus.

\section{Related Work} \label{sec: Relatedwork}
The detection and sorting of components to enable different R-strategies such as reuse, repair, remanufacturing, and recycling has gained significant traction over the last decade. Driven by the need to safeguard components and resources, science and industry alike have explored different options to enable these processes. Especially for circuit boards and SMDs (surface-mounted devices), the demand is rising constantly \cite{Stoddard}.

Regarding systems for object recognition tasks in automated systems, allowing the acceleration of the disassembly of E-Waste, Puttero et al. have investigated the usage of deep learning models for classification. As a use case, different configurations of ARDUINO\textregistered boards were classified \cite{Puttero}. Although the applicability of the approach was highlighted, it still has to be proven that it is applicable in a real industrial-grade scenario. 

A similar approach was investigated as well by Soomro et al. \cite{Soomro}, using, instead of a YOLO-based approach for classification, a pretrained EfficientNet-B3 model on a mixed combination of PCB datasets. Using a similar dataset mix, Sharma and Kumar have investigated the detection of ICs on PCBs with a YOLO-v3 detection model \cite{Sharma}. 

While Sharma and Kumar have investigated the detection of ICs \textbf{on} PCBs, Lu et al. \cite{Lu} have used YOLO-V3 for classifying six different kinds of components after they were already removed from the PCB. Highly relevant for both the disassembly process itself as well as the sorting of components, they also highlighted the degradation of component condition based on the desoldering process of SMBs, pointing out the reduction in overall precision based on the corresponding component type. 

Although the approaches have all shown the potential of the corresponding process, these are only partially suitable for the described use-case of ours, since our goal is not only the sorting of different SMBs by type, but also to enable the identification of especially high-value or highly demanded ICs.  

Shifting the scope to the automation of sorting processes for SMBs and electronic components, Giannikos et al. \cite{Giannikos} presented a system based on X-Ray imaging, featuring a Delta Robot actuator and suction end effector to remove the components from the conveyor belt. Specializing in the detection of dense and thin materials, the system is designed for the sorting of objects containing batteries. 

An automated system featuring a Delta Robot for sorting ICs was also presented by Rapolti et al. \cite{Rapolti}. Contrasting the system presented by Giannikos et al., the intended purpose here is the analysis of resources in the ICs to determine how to sort them to enhance overall resource recovery. Therefore, hyperspectral images were recorded with a NIR camera to enable the sorting process. 

In terms of automated systems, both Giannikos et al. and Rapolti et al. have designed systems to search for specific objects and sort them accordingly. However, for the intended purpose of searching specifically for a type of chip, neither system is optimized.

%Component sorting (PCBs from Circuit boards): 
%\begin{itemize}
%\item \url{https://www.sciencedirect.com/science/article/pii/S0301479723025677}
%\item \url{https://arxiv.org/abs/2406.17162}
%\item \url{https://papers.ssrn.com/sol3/papers.cfm?abstract_id=7020746&utm_source=openai}
%\item \url{https://papers.ssrn.com/sol3/papers.cfm?abstract_id=6394598}
%\item \url{https://www.sciencedirect.com/science/article/pii/S0956053X21005560?utm_source=chatgpt.com} 
%\end{itemize}

%Component removal with robots: 
%\begin{itemize}
%\item \url{https://www.mdpi.com/2673-4591/127/1/25?utm_source=openai}
%\item \url{https://arxiv.org/abs/2512.05599?utm_source=openai}
%\item \url{https://www.mdpi.com/2075-163X/11/11/1292?utm_source=openai}
%\end{itemize}

\section{Description of the Scenario} \label{sec: Scenario}

This section establishes the motivational background of the industrial-grade sorting task, details the conceptual AI-based solution, and briefly outlines the context of its realization.

\subsection{Problem Description}

As stated in Section \ref{sec: RelatedWork}, in current electronic waste (e-waste) recycling facilities, the sorting of reusable ICs (such as CPUs) is often still done manually~\cite{Lu, Puttero}. A human worker inspects chips on a conveyor belt and compares the text printed on each chip's integrated heat spreader against a \textit{Most Wanted List (MWL)}, which is a catalog of chip models that are considered economically valuable and suitable for resale or refurbishment by the corresponding Recycler. Chips identified as matches are hand-picked and separated for reuse, while the rest are sent for material recycling. This is challenging, since the workers have to visually identify chips that are from diverse sources like other industry sectors or households where the surface wear and contamination vary.

To address this circumstance, we explore in the scope of this paper the possibilities of an automated system concept to take over such tasks. Given a MWL of target chip models, the system must detect, identify, and physically sort individual ICs. Key challenges include: 
\begin{itemize}
	\item \textbf{Changing identification targets:} The set of valuable chips changes as market prices, component availability, and customer demand shift. The sorting system must accommodate frequent changes to the target catalog without requiring modifications to the underlying detection or classification logic.
	\item \textbf{Reliable gripping:} Chips arrive in arbitrary orientations and vary in size. The system must reliably determine a suitable gripping position to enable robust physical handling even when chips are irregularly placed on the working surface.
	\item \textbf{Speed and adaptability:} Valuable chips must be identified quickly and reliably under dynamic conditions as they would be encountered in a real factory.
\end{itemize}

\subsection{Proposed Solution}

The core idea is to replace the manual labor with an \textbf{AI-assisted automated sorting system}. First, an object detector localizes chips in the camera image. Then an optical character recognition (OCR) model reads the text markings on each detected chip. The combination of spatial detection and text recognition forms the basis of the classifier. A chip is classified as \textit{reuse} if its detected text can be matched with sufficient confidence against an entry in the MWL. Chips whose text cannot be read or whose text does not match any List entry are classified as \textit{recycle}. This decision drives the subsequent physical sorting action.
The approach involves the following key components:
\begin{itemize}
	\item \textbf{Automated chip detection:} A camera captures images of the working surface, i.e., the conveyor belt. A YOLO based object detector, which is trained on chip imagery, localizes each chip and produces a pixel-space bounding box.
	\item \textbf{Text recognition and matching:} The detected chip regions are cropped and processed by a vision-language OCR model (GLM-OCR) to extract the text markings. The extracted text is then matched against the MWL using fuzzy string matching (RapidFuzz \cite{rapidfuzz}) to counteract common OCR character confusions (like \texttt{O}$\leftrightarrow$\texttt{0} or \texttt{I}$\leftrightarrow$\texttt{1}).
	\item \textbf{Coordinate transformation:} Gripping the chip requires translating the pixel coordinates of the bounding box center $(u,v)$ into a robot frame target location $(x,y)$. Because the workspace is a flat surface at a constant height $z$, this coordinate transformation is effectively modeled by a \textit{planar homography} $H$.The homography matrix is calibrated through a touch-off procedure using known pixel-to-world correspondences. 
	\item \textbf{Robotic pick and place:} Based on the computed pick pose and the identification result, a robot arm equipped with a vacuum gripper picks the chip and places it into the designated storage unit. The orientation of the gripper relative to the chip is relevant, as chips arrive in arbitrary orientations on the working surface.
	\item \textbf{Human support:} The system supports the human worker by fully automating the identification and sorting process, updating his assessment to monitoring the system rather than performing the cognitively demanding visual matching task himself. 
\end{itemize}

\section{Prototype System}
\label{sec: System}
The concrete hardware setup and software architecture developed to address the presented scenario are described in the following section. Further, the perception pipline is presented as well as robot movement.
\subsection{Robot Station}
\label{robostation}
\begin{figure}[htbp]
	\centering
	\includegraphics[width=\linewidth]{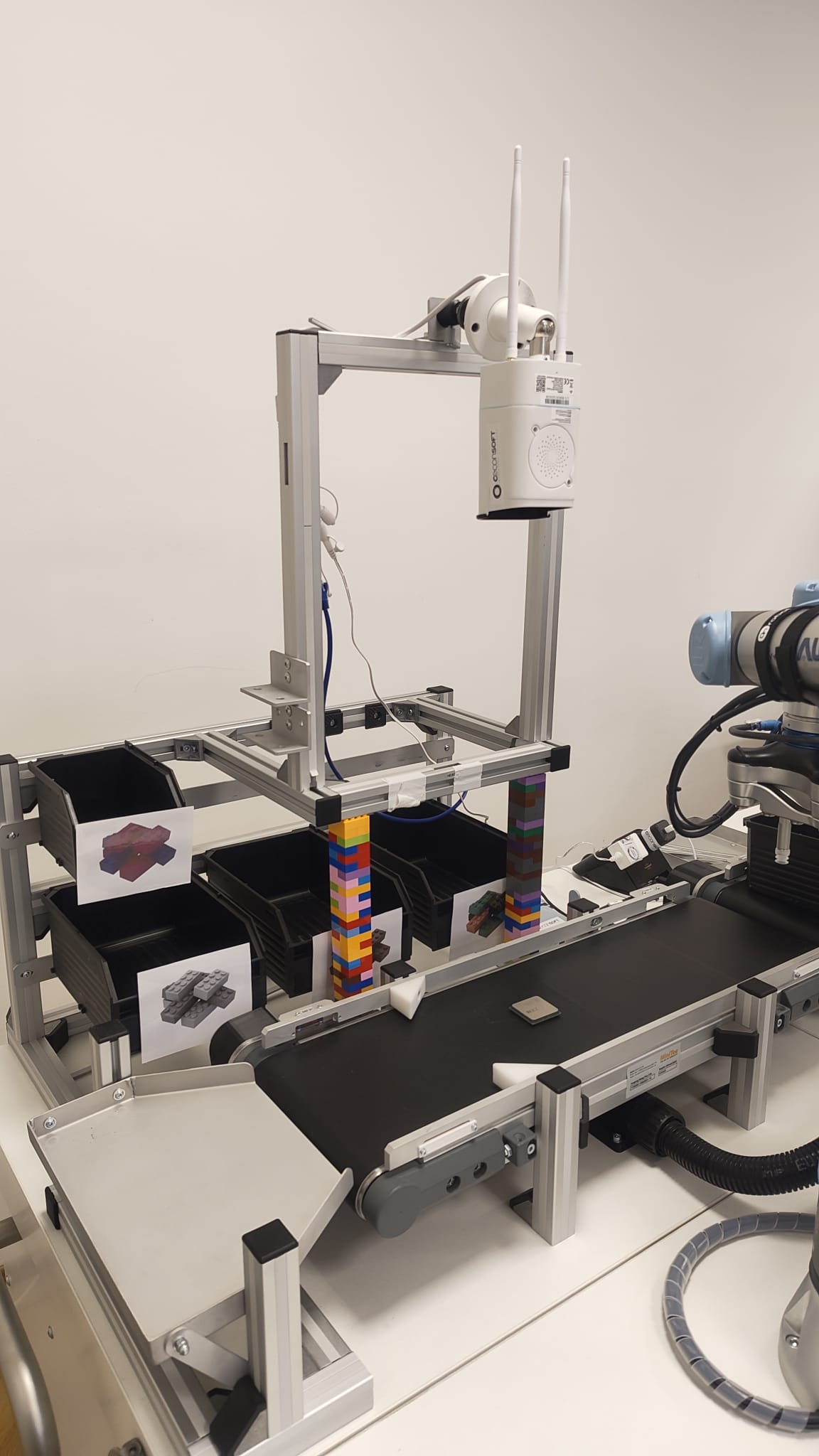}
	\caption{Experimental setup of the prototype system. The station consists of a conveyor, an overhead camera, sorting bins, and the robot workspace.}
	\label{fig:HARDWAREVIEW}
\end{figure}

The setup is built around an existing dual-arm cell with two Universal Robots UR5e arms [ur5e] \cite{UR5e} (6 DoF, 5 kg payload, 850 mm reach), referred to as Alice and Bob. The system prototype uses only Alice, while Bob remains available for future extensions such as parallel sorting or more difficult handling tasks. The station comprises:

\begin{itemize}
	\item \textbf{Gripper:} an OnRobot VG10 electric vacuum gripper [vg10]\cite{VG10} on Alice. Suction suits the flat, smooth top surface of ICs, whose low height leaves little room for gripper fingers. Its tool center point (TCP) lies 130.6 mm below the flange and is modelled as a separate frame, so pick poses are commanded directly for the suction cup.
	\item \textbf{Camera:} a Reolink RLC-811WA IP camera mounted statically above a fixed region, the Identify \& Pick Zone, facing at a 90° angle from the planar level, as depicted in \ref{fig:HARDWAREVIEW}. It delivers 4K images (3840 x 2160 px) via RTSP. The high resolution is needed to read the small surface markings of the components, and the fisheye lens covers the whole zone at the cost of barrel distortion towards the image borders. The mounting height is a trade-off between image resolution and the clearance the gripper needs to reach under the camera. 
	\item \textbf{Bins:} a Reuse Bin for sought-after components and a Recycle Bin for all others. 
	\item \textbf{Main PC Controller:} Ubuntu 22.04 with ROS 2 Humble, connected to the robot controllers via Ethernet. All neural network inference runs on its CPU.
\end{itemize}

\subsection{Software Architecture}
\label{sysarch}
The software is based on ROS~2~\cite{Macenski} and organized in two levels, both shown in Fig.\ref{fig:SOFTWAREVIEW}

\subsubsection{First level: CbC system and robot subsystem}
The robot subsystem is a self-contained ROS~2 stack that owns all hardware access to both arms. It builds on ros2\_control \cite{Chitta} and the Universal Robots ROS 2 driver \cite{UR}, which exchanges joint commands and states with each controller in a 500 Hz loop, and on MoveIt 2 \cite{Coleman} for motion planning. Towards applications, it exposes three task-agnostic actions per arm, namespaced by arm name (e.g. \verb|/alice/...|):

\begin{itemize}
	\item \verb|move_joints|: move to a joint configuration,
	\item \verb|move_cartesian|: move a selectable tool frame to a target pose given in any coordinate frame,
	\item \verb|move_cartesian_sequence|: move the tool frame through a list of such poses.
\end{itemize}

\noindent All three actions share one set of result codes (e.g. planning failure, execution failure, invalid goal), so clients can handle failures uniformly. The ChipByChip (CbC) system treats the robot subsystem as a black box and uses only these interfaces for movement commands. It therefore contains no robot-specific code, while the robot subsystem can be reused unchanged as the motion layer for future projects on the same cell. The gripper, which the robot subsystem exposes via REST, is wrapped into a ROS service (Subsection Movement \& Gripper \ref{movementgripper}), so the CbC system is purely ROS-based. At start-up, the CbC system checks that these interfaces are reachable before loading its vision models, so an unavailable cell is reported immediately.

\subsubsection{Second level: the CbC system}
\begin{figure}[htbp]
	\centering
	\includegraphics[width=\linewidth]{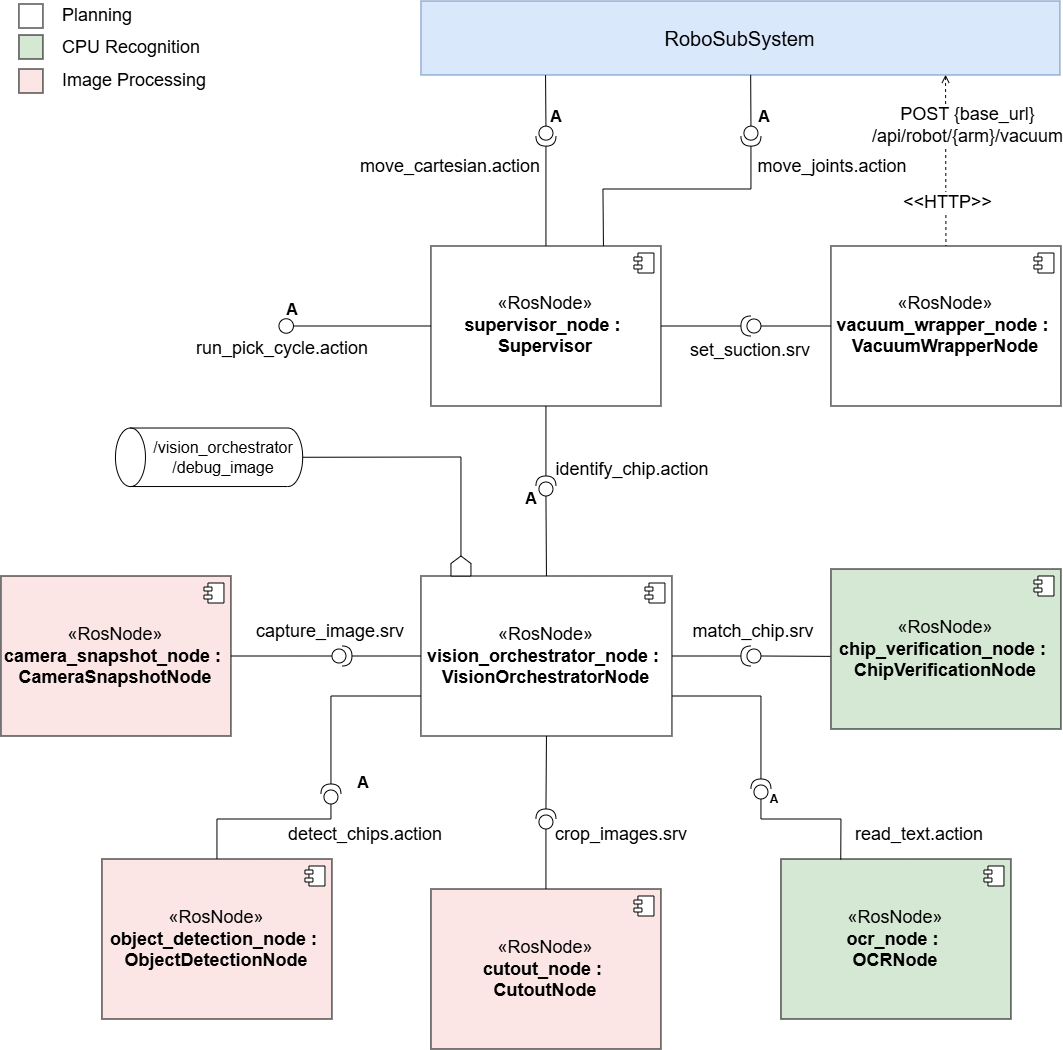}
	\caption{Image of the Software Architecture depicting the nodes of the ROS2 Middleware system. The ccolor-codingshows the corresponding task layer the nodes belong to (planning, recognition, and processing)}
	\label{fig:SOFTWAREVIEW}
\end{figure}

The CbC system consists of eight nodes (Fig. \ref{fig:SOFTWAREVIEW}), whichs functionalities are described in the following subsections:
\begin{itemize}
	\item \textbf{Coordination:} the \verb|SupervisorNode|, which executes the sorting process, and the \verb|VacuumWrapperNode| for the VG10 gripper.
	\item \textbf{Perception:} the \verb|VisionOrchestratorNode|, which exposes the complete identification as one action, and the five pipeline nodes it manages (\verb|CameraSnapshotNode|, \verb|ObjectDetectionNode|, \verb|CutoutNode|, \verb|OCRNode|, \verb|ChipVerificationNode|)
\end{itemize}

\begin{figure}[htbp]
	\centering
	\includegraphics[width=\linewidth]{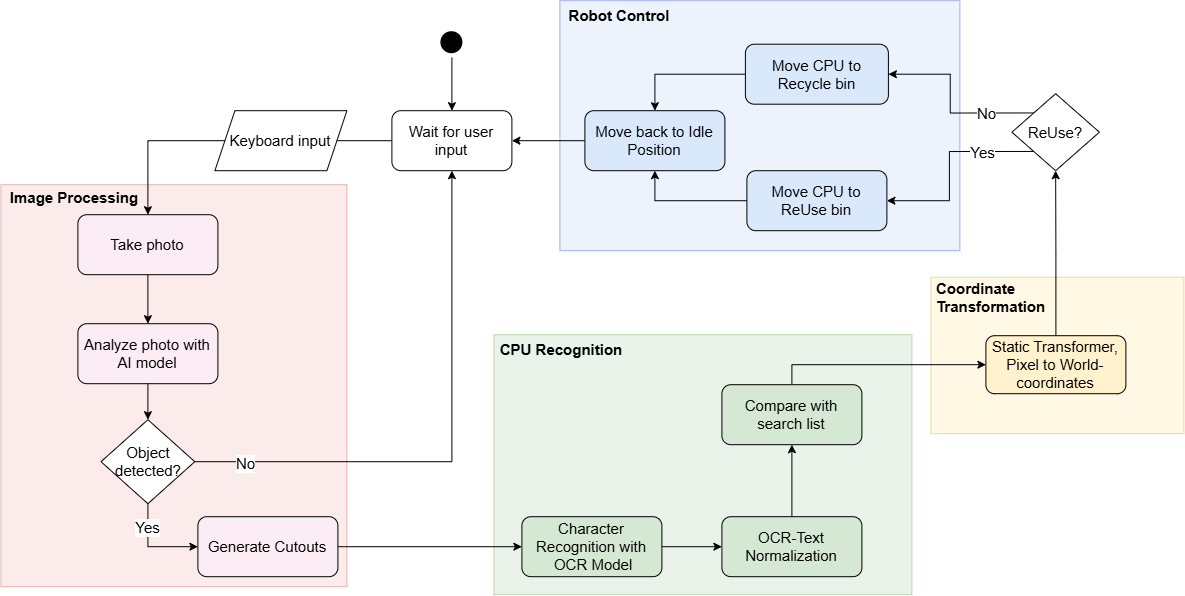}
	\caption{Image of the Activity Diagram}
	\label{fig:ACTIVITYVIEW}
\end{figure}

\noindent Short, deterministic requests are implemented as ROS 2 services, and long-running steps such as neural network inference and robot motions are implemented as actions, which provide feedback and cancellation. All message, service, and action definitions are collected in one shared interface package. Each Pick Cycle processes exactly one component, which an operator places in the pick zone before triggering the \verb|run_pick_cycle| action. As shown in the activity diagram in Fig. \ref{fig:ACTIVITYVIEW}, the \verb|SupervisorNode| requests the identification, converts the component's pixel position into a pick pose, selects the Reuse or Recycle Bin, executes the pick-and-place motion, and returns the arm to its idle position. The result reports success, the error code of a failed step, and the chosen bin.

\subsection{Perception Pipeline}
\subsubsection{Pipeline and node communication}
The Vision Orchestrator runs the identification in five steps behind the \verb|identify_chip.| action:
\begin{enumerate}
	\item \verb|capture_image| (service): grabs a fresh frame from the camera stream, discarding buffered frames.
	\item \verb|detect_chips| (action): a YOLO detector \cite{yolo26} returns a bounding box and a coarse category (CPU, RAM) per component.
	\item \verb|crop_images| (service): crops each bounding box from the full-resolution frame, so the OCR can recognize the markings at native resolution.
	\item \verb|read_text| (action): reads the text on each crop with GLM-OCR \cite{GLMOCR}, a 0.9-billion-parameter vision-language model. It is an action because CPU inference takes several seconds per image.
	\item \verb|match_chip| (service): compares the text with the list of sought-after parts (the MWL) and returns the matched part type and a known flag. 
\end{enumerate}

\noindent The steps exchange index-parallel arrays, so the i-th box, crop, text, and match refer to the same component. The result contains the category, the pixel bounding box, the raw text, the part type, and the known flag of each component. Returning pixel coordinates keeps the perception independent of the robot, with all robot calibration information concentrated in the \verb|SupervisorNode|.

\noindent Stage failures and negative results are distinguished:

\begin{itemize}
	\item an unreachable or failing stage aborts the identification,
	\item no detection ends the cycle before any robot motion,
	\item unreadable or unmatched text marks the component as unknown, which routes it to the Recycle Bin.
\end{itemize}

A component thus reaches the Reuse Bin only after a positive verification. The verification is deliberately conservative, preferring no match over a wrong match. Candidate identifiers are extracted from the normalized OCR text, including ordering codes such as Intel S-Spec numbers, which lookup tables map to the model name. Candidates of a compatible processor family are scored against the MWL with RapidFuzz \cite{rapidfuzz}, tolerating typical OCR character confusions. A match requires a score above a threshold (70/100) and, optionally, a margin to the second-best candidate. The MWL of the prototype contains 217 processor models.

% Trainingdata

\subsubsection{Training Dataset Construction}
The dataset was compiled on the Roboflow platform \cite{roboflow}, aggregating 1,334 publicly available, pre-annotated electronic component images. As specific component identification occurs in the subsequent OCR stage, all processors were consolidated into a single generic 'CPU' class.
The resulting dataset was partitioned into 1,040 training and 294 validation images.

Additionally, a test set of 103 images of unique CPUs was captured directly with the physical overhead camera under ambient lighting at a top-down viewing angle.
The separation of internet-sourced training images and self-captured test images allows for the evaluation of how well the internet-trained model generalizes to the target domain.

\subsubsection{Model Architecture and Training Procedure}
The employed model is YOLO26x \cite{yolo26}. Initialized from pretrained weights, it was fine-tuned for single-class object detection.
Training was conducted on an NVIDIA RTX 3090 Ti GPU at the TU Clausthal AI Lab with the AdamW optimizer ($\text{lr}_0 = 5 \times 10^{-4}$, weight decay $= 5 \times 10^{-4}$), a 5-epoch warmup (momentum 0.5), a batch size of 8 for $1280 \times 1280$-pixel images, and a maximum of 600 epochs. Periodic checkpoints were saved every 25 epochs, in addition to the the checkpoint with the best validation performance.

To narrow the domain gap between internet imagery and the real-world setup, a comprehensive augmentation pipeline was applied. The pipeline combined geometric distortions (shear, perspective distortion, and random in-plane rotation) with photometric variations (hue and color jitter). Structural augmentations including MixUp, Copy-Paste and Mosaic were additionally applied, with Mosaic deactivated during the final training stage to allow fine-tuning on realistic, unfragmented images.

\begin{figure}[htbp]
	\centering \includegraphics[width=\columnwidth]{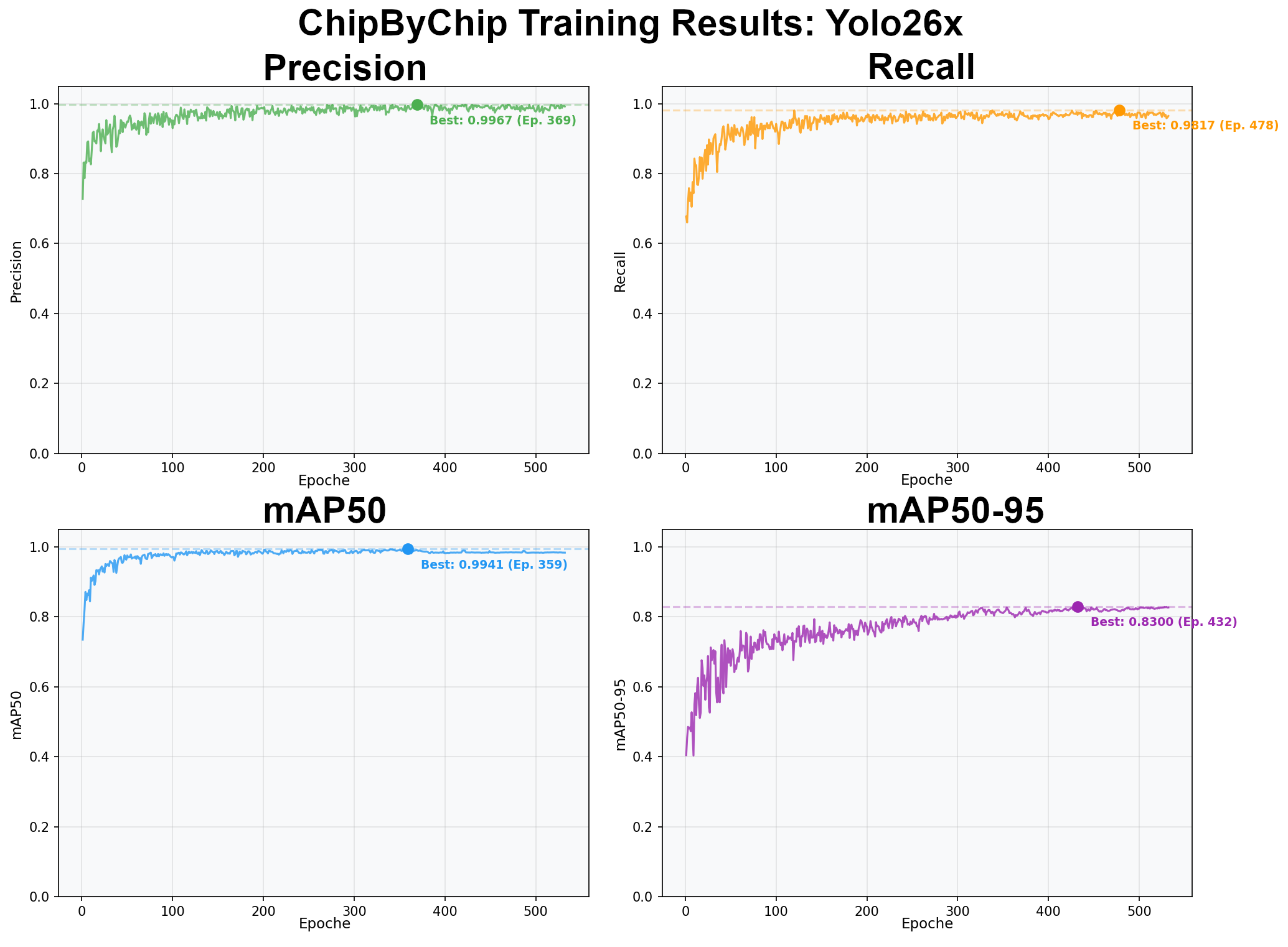}
	\caption{Validation performance metrics over 532 training epochs. Precision stabilizes above 0.99 around epoch 200, recall remains near 0.97, and mAP50 nears 0.99.}
	\label{fig:metrics_curves}
\end{figure}

\subsubsection{Training Results}
Training was completed in 17 hours and 35 minutes, terminating at 532 epochs triggered by early stopping with no performance improvement observed over the preceding 100 epochs. On the internet-sourced validation split, the model achieved an mAP50 of 0.984, a precision of 0.996, and a recall of 0.968 (Fig.~\ref{fig:metrics_curves}).

Since the validation images originate from the same internet distribution as the training data, all saved checkpoints were subsequently evaluated on the 103 self-captured test images at a confidence threshold of 0.25. As Table~\ref{tab:test_results} shows, the model from epoch 225 achieved the best target-domain balance and was selected for physical deployment.

\begin{table}[htbp]
	\caption{Checkpoint performance on self-captured test images (confidence threshold of 0.25).}
	\label{tab:test_results}
	\centering
	\begin{tabular}{|l|c|c|c|c|}
		\hline
		\textbf{Checkpoint} & \textbf{mAP50} & \textbf{Precision} & \textbf{Recall} & \textbf{F1} \\
		\hline
		\textbf{Epoch 225} & \textbf{0.954} & \textbf{0.956} & \textbf{0.956} & \textbf{0.956} \\
		Epoch 275 & 0.952 & 0.949 & 0.946 & 0.948 \\
		Epoch 432 (Val Best) & 0.903 & 0.969 & 0.902 & 0.934 \\
		Epoch 500 & 0.923 & 0.984 & 0.922 & 0.952 \\
		Epoch 525 & 0.934 & 0.980 & 0.927 & 0.953 \\
		\hline
	\end{tabular}
\end{table}

\subsubsection{CPU Identity Matching and Verification}

\begin{figure}[htbp]
	\centering
	\includegraphics[width=\columnwidth]{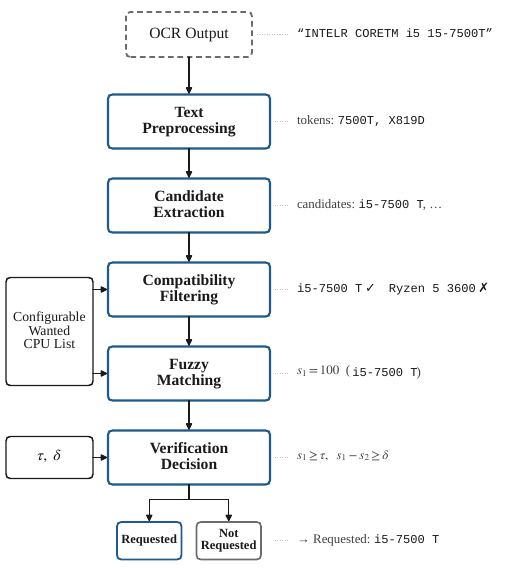}
	\caption{CPU identity matching and verification pipeline from OCR output to
		the final requested/not-requested decision, with a running example (right).}
	\label{fig:cpu_identity_matching}
\end{figure}

Following object detection, the detected processor region is processed by the OCR component of the perception pipeline, which supplies the recognized text to the verification module. A direct comparison of the OCR output with the configurable MWL is unsuitable, since processor markings may contain OCR-induced character substitutions, additional manufacturing codes, and incomplete model designations. The recognized text is therefore normalized and converted into CPU-specific model candidates using manufacturer- and family-specific patterns
(Fig.~\ref{fig:cpu_identity_matching}).

Each candidate is subsequently checked against entries of the MWL. Candidate--target pairs with inconsistent processor families or model keys are rejected before fuzzy string matching is applied. The remaining candidates are scored using the RapidFuzz library~\cite{rapidfuzz}. The best candidate is accepted if its score $s_1$ reaches the threshold $\tau$ and exceeds the second-best score $s_2$ by at least the margin $\delta$, where $s_2$ is zero if no second candidate exists. The current configuration uses the \texttt{ratio} scorer with $\tau=70$ and $\delta=0$; the margin criterion therefore imposes no additional restriction in the current setup. A systematic optimization of the similarity threshold was outside the scope of the present work.

Since the requested processors are defined by the MWL, the sorting objective can be changed without retraining the object detector or the OCR model. The resulting requested/not-requested decision is forwarded to the subsequent sorting process.

\begin{figure}[htbp]
	\centering
	\includegraphics[width=\columnwidth]{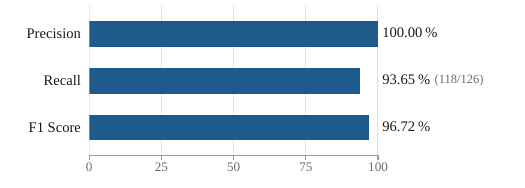}
	\caption{CPU identification performance on 205 evaluated benchmark samples.}
	\label{fig:cpu_identification_performance}
\end{figure}

The OCR-based identification and verification approach was evaluated on a benchmark of 280 image samples acquired from physically cleaned processors. For the reported evaluation, 75 samples assigned to the separate \textit{unreadable} category were excluded, leaving 126 requested and 79 non-requested samples. Of the 126 requested samples, 118 were identified correctly, while all 79 non-requested samples were rejected. This corresponds to a precision of 100\,\%, a recall of 93.65\,\%, and an F1 score of 96.72\,\% (Fig.~\ref{fig:cpu_identification_performance}). The eight remaining errors were false-negative no-match cases. Inspection of the corresponding OCR output showed that model identifiers were either misrecognized, resulting in incompatible candidates, or could not be extracted as a usable model candidate.

\subsection{Movement and Gripper}
\label{movementgripper}
\subsubsection{Motion interfaces of the robot subsystem}
\label{motioninterfaces}
The motion actions of Subsection \ref{robostation} are provided by a C++ action server developed as part of this work, which holds one MoveIt 2 planning interface per arm.
\noindent \verb|move_joints| is planned and executed directly by MoveIt 2.
\noindent For \verb|move_cartesian|, the goal is transformed into the world frame via tf2, the client-selected tool frame (e.g. the VG10 TCP) is resolved, and the pose is converted into a joint target by inverse kinematics (IK) before planning.

A key design decision is the choice among multiple IK solutions. Since the UR5e wrist joints can rotate two full revolutions, a spatially close pose can be reached by a distant joint configuration, which results in a large reconfiguration motion of the whole arm.
\noindent The server prevents this in two ways:

\begin{itemize}
	\item the IK solver is seeded with the current joint state and restricted to plus or minus $\pi/2$ per joint around it,
	\item any solution deviating by more than $\pi$ in a single joint is rejected as a planning failure.
\end{itemize}

\noindent Further properties of the server:
\begin{itemize}
	\item goals are validated before planning (e.g. invalid quaternions are rejected),
	\item execution is monitored at 10 Hz, so a cancellation stops the arm mid-motion,
	\item Cartesian motions publish the current tool pose and the distance to the goal as feedback,
	\item all the actions are covered by integration tests using the ROS 2 launch testing framework.
\end{itemize}

\subsubsection{Process control with a behavior tree}
The Supervisor implements the Pick Cycle as a behavior tree \cite{Colledanchise} with BehaviorTree.CPP \cite{Faconti}, which expresses sequencing, branching and error recovery directly in the tree structure. Each leaf wraps one ROS 2 call (\verb|IdentifyChip|, \verb|MoveJoints|, \verb|MoveCartesian|, \verb|SetSuction|) or one computation (\verb|PixelToWorld|), and calls are polled asynchronously so running motions can be cancelled. After \verb|IdentifyChip| and \verb|PixelToWorld| (Section \ref{pixeltoworld}), the known flag selects one of the instances of a \verb|PickAndPlace| subtree, parameterized with the poses of the respective bin:

\begin{enumerate}
	\item move to a fixed pick hover configuration,
	\item move the suction cup to the pick pose (Cartesian),
	\item suction on,
	\item move to the hover configuration above the bin, then descend to the drop configuration,
	\item suction off,
	\item return to the bin hover configuration, then to the idle configuration.
\end{enumerate}

\noindent The bin hover configuration makes both the descent and the retreat vertical, avoiding collisions with the bin rim or components inside. The pick hover configuration was added after hardware tests showed that the arm reached the correct pick pose along trajectories that varied from cycle to cycle, so every Cartesian pick now starts from the same known configuration. All six fixed configurations are taught on the real robot and stored as parameters.
Error handling is fail-fast: if a motion or gripper step fails, a fallback branch switches the suction off, returns the arm to the idle configuration and reports the error code of the failed step.
Failures before any motion, such as an empty zone or a pick pose outside the permitted workspace, end the cycle without moving the arm.
Instead of automatic retries, the operator re-places the component, which keeps the tree simple and the arm always in a defined state.

\subsubsection{Pixel-to-world transformation}
\label{pixeltoworld}
Since the work surface is flat and components are picked from above, the bounding box center $(u, v)$ is mapped to world coordinates $(x, y)$ by a planar homography $\mathbf{H}$ \cite{Hartley}:
\begin{equation}
	\begin{pmatrix} x' \\ y' \\ w \end{pmatrix}
	= \mathbf{H}
	\begin{pmatrix} u \\ v \\ 1 \end{pmatrix}
	\qquad \text{with} \qquad
	x = \frac{x'}{w}, \quad y = \frac{y'}{w}
\end{equation}
The height $z$ is constant and the tool points straight down, so the component's rotation is ignored. Unlike a full camera calibration with a camera-to-robot transformation, the homography maps pixels onto the surface plane in one step and implicitly contains camera height, tilt and offset.

$\mathbf{H}$ is estimated by touch-off: a component is placed at several positions in the zone, its bounding box center is read from the pipeline, and the suction cup is guided by hand onto the same point to record its world coordinates. $\mathbf{H}$ is then computed with OpenCV \cite{Bradski}, and pick poses outside a permitted workspace rectangle are rejected. The current calibration uses seven point pairs with fitting residuals of about 5 mm on average and 10 mm at most.
Since no held-out points were recorded and the wide-angle distortion is not yet corrected, the actual accuracy may be lower, especially towards the image borders.
%This was sufficient to pick the processors in the tests so far, but lens undistortion before the homography and more calibration points are the next steps.

\subsubsection{Gripper integration}
\label{gripper}
The VG10 is controlled via the REST interface of the robot subsystem. A thin wrapper node exposes it as a ROS 2 service \verb|set_suction| with a single on/off flag, while the vacuum level (80 \%), suction channel and settling time are wrapper parameters. Communication errors are reported as failed calls and trigger the fail-fast recovery. As the interface provides no vacuum feedback, a failed grasp is currently not detected; evaluating the vacuum level after gripping is a planned extension.

\subsubsection{Preliminary results}
\label{preresults}
The complete Pick Cycle, from trigger through identification and pick-and-place into the correct bin back to the idle configuration, was verified first in simulation mode of the robot subsystem, then end to end on the real cell, including the fail-fast recovery path. The remaining open issue is the approach motion: as the Cartesian pick motion is planned in free space, a straight vertical descent onto the component is not guaranteed. The pick hover configuration and the restricted IK search mitigate but do not eliminate this, and a constrained Cartesian path for the final approach is planned as future work.

\section{Discussion \& Limitations}
\label{sec: Discussion}

The proposed system operates end to end on real hardware. This section interprets the reported results, positions the approach relative to prior work, and states the limitations of the perception and manipulation subsystems together with the dataset and evaluation basis on which the results rest. The results correspond to a first test cell and should be read accordingly.

\subsection{Discussion}

Two aspects of the results need closer interpretation: the domain dependence of the detector and the identification stage.

The detector performs reliably well but exhibits a clear domain dependence. Across the saved checkpoints, validation performance on the internet imagery continues to improve while performance on self-captured images peaks at approximately epoch~225 and subsequently declines. This behavior is consistent with overfitting to the source distribution rather than a capacity limitation of the model. In practice this means the main bottleneck for deployment is having representative data covering worn and degraded end-of-life parts. Selecting the deployed checkpoint on the target-domain test set rather than on the internet validation split is therefore not an incidental choice but a necessary one, and is reported as such.

The identification stage is configured to operate conservatively. On the evaluation benchmark it attained a precision of 100\,\% at a recall of 93.65\,\%: no non-requested chip was accepted as requested, at the cost of eight requested chips on which the system returned no match (false negatives) because their markings could not be read or resolved into a valid model candidate. This operating point makes sense for a recycling context, where the two error types carry very different costs. Routing an identifiable chip to recycling forfeits a potentially valuable part, whereas accepting an incorrect identification contaminates the reuse stream; the latter is the more costly error. The decision rule is consequently designed to prefer abstention over an uncertain match. This also motivates a future refinement: replacing the empirically tuned similarity threshold with a calibrated decision rule that targets an explicit, user-specified error rate.

With respect to prior work, the present contribution is complementary and is mainly one of scope and integration rather than in a higher-scoring individual module. Most closely related efforts address electronic-component recovery at the level of classification or detection\cite{Puttero, Soomro, Sharma, Lu}, or automate physical sorting of components\cite{Giannikos, Rapolti}. Such systems typically terminate at a recognized component class. In contrast, the proposed cell closes the loop from camera trigger to sorted bin, comprising detection, text-based identification of the specific processor model, a reuse-versus-recycle decision, and pick-and-place on real hardware. Two properties distinguish the approach. First, the sorting objective is defined entirely by the configurable MWL and can therefore be changed without retraining the detector or the OCR model, in contrast to systems whose categories are fixed at training time. Second, identification is based on reading and verifying the printed model markings rather than on component-type classification alone. A direct numerical comparison of detection or identification scores with these works is not reported, since the respective results are obtained on different datasets, component classes, and task definitions, so a cross-dataset comparison would not be meaningful. A controlled benchmark on a shared dataset is left to future work.

\subsection{Perception and recognition}
Detection is reliable within its domain: on the self-captured test set the selected checkpoint attains an F1 score of approximately 0.96 with high precision, indicating that chips present in the fixed zone are detected consistently and that false detections are rare. The limitations arise at the boundaries. First, a domain gap persists between the internet-sourced training imagery and the deployment camera as discussed above; degraded end-of-life parts exhibiting heavy wear, corrosion, residue, bent pins, or missing markings are under-represented in training and are the most likely failure mode. Second, detection is sensitive to environmental factors that the controlled cell currently holds fixed, namely the top-down illumination, the plain background of the pick zone, and the fixed camera geometry. The wide-angle (fisheye) lens is not undistorted prior to use, which additionally reduces localization accuracy towards the image borders. Lastly, the detector only partly captures chip pose: it localizes arbitrarily rotated chips, but the axis-aligned bounding box it produces carries no orientation estimate. Recognition faces the known difficulty of reading small, low-contrast, laser-etched markings, with the residual identification errors being no-match cases from misrecognized or non-extractable model identifiers rather than incorrect matches.

\subsection{Trajectory planning and gripper} 
The main manipulation limitations concern motion and scene complexity: the cell processes one manually placed chip per cycle and assumes it is single, well-separated, and roughly planar. Closely spaced, overlapping, or stacked chips are not resolved, and because the cell has no running conveyor it cannot pick components in motion; moving-belt operation is out of scope. The pick position is obtained by mapping the bounding-box center to the work surface, so the gripper is positioned at the geometric center of the detected box and approaches vertically at a constant height. This assumes the box center is a valid suction point, which does not hold for larger assemblies such as populated boards; and since the detector provides no orientation estimate, the approach cannot be made orientation-aware. The homography is calibrated by manual touch-off, with fitting residuals of approximately 5 mm on average and up to 10 mm in the worst case, so positioning accuracy constrains the minimum chip size and spacing the cell can handle. A further limitation is the final approach: the Cartesian pick motion is planned in free space, so a strictly vertical descent is not guaranteed; a fixed pre-pick posture and a restricted inverse kinematics search mitigate but do not eliminate off-axis approaches. The OnRobot VG10 vacuum gripper provides no vacuum or pressure feedback, so a failed grasp is detected only as a downstream failure. Finally, placement is an open loop release above the bin: acceptable for robust processor packages, but a potential source of mechanical damage for fragile components, which would require a controlled placement motion.

In summary, the present cell demonstrates the concept under favorable and controlled conditions, and the open problems are concentrated at the transitions towards a realistic recycling line: robustness to worn parts and variable environments, handling of multiple and moving components, orientation- and geometry-aware grasping, closed-loop verification of grasping and placement, and the measurement of an end-to-end success rate. 

\section{Conclusion \& Outlook} \label{sec: Conclusion} %\todo{shorten down to max. 1/2 pages; ponts already mentioned in detail in the discussion & limitation sections can be simplified here; }

The system demonstrates that AI-assisted robotic sorting of high-value processor chips from e-waste is technically feasible in a lab environment. A YOLO-based detector, a vision-language OCR model and a verification stage jointly identify requested chips from a configurable MWL, while a robot with a vacuum gripper executes the corresponding pick-and-place motions. The ROS2-based software separates a reusable robot subsystem from an application-specific perception and orchestration layer, enabling a clean interface between motion control and higher-level logic.  
%The prototype achieves high detection performance on images from the deployed camera and, for chip identification, 100\%  precision at 93.65\%  recall on a benchmark of cleaned processors. 
In the current operating point, the system deliberately abstains when markings are ambiguous or unreadable, which avoids contaminating the reuse stream at the cost of missing some valuable parts. End-to-end experiments confirm reliable operation under controlled conditions validate the core concept and abstractions, while also exposing limitations in calibration accuracy, approach trajectories and robustness to realistic contamination.  

%\todo{die nächsten beiden Absätze am besten zusammenfassen}
Future work will focus on bridging the gap from this test cell to realistic recycling scenarios. This includes handling multiple and partially overlapping chips in one scene, estimating chip orientation to support orientation-aware gripping, and extending the approach to more complex assemblies such as motherboards, where safe grasp points are not located at the geometric center. Moving from a static pick zone to conveyor-based operation will require synchronized perception and tracking, prediction of pick poses over time and time-constrained motion planning.  
The further development of the modular, reusable architecture is therefore critical. The clear separation between the robot subsystem and the application should be preserved and strengthened, so that improved perception pipelines, grasp planners or OCR components can be exchanged without changes to the motion layer. This modularity is key for transferring the concept to other domains, for example pill sorting or labeled industrial components.

%\todo{das würde ich ganz raus nehmen} In parallel, extending the datasets with worn, soiled and damaged parts, improving illumination and image pre-processing will be necessary to increase robustness. Combined with the modular software design, these steps can transform the current demonstrator into a flexible building block for industrial recycling systems and related applications in the circular economy.

%Outlook
%\begin{itemize}
%\item Adaptability through detection of different orientations, angels and highes
%\item Bigger challenge through multiple chips next to each other (e.g. overlapping)
%\item Other computer components like motherborards, where finding the right grasping point (especially not the middle) is a challenge
%\item Completly other domains (e.g pill sorting)
%\item Planning side and larger systems
%\item Belt integration
%\end{itemize}

\section*{Acknowledgment}

The proposed solution was implemented and validated as part of a DigiTec project~\cite{digitec project} in the Digital Technologies Study Program. ICs from actual e-waste disassembly streams, along with a representative MWL, were provided by ELPRO Elektro Recycling GmbH, an industrial recycling partner.  

The authors would like to thank ELPRO Elektro Recycling GmbH 
(Braunschweig, Germany) for providing ICs from 
e-waste disassembly streams and the MWL used in 
the evaluation of this system. We would also like to thank the team members Mica Czekay, Erich Feifert, and Robert Werner for their support.

%\section*{References}


\begin{thebibliography}{00}
\bibitem{Schuh}  P. Schuh, D. Schneider, L. Funke, and et al., “Cost-optimal spare parts inventory planning for wind energy systems”, Logistics Research, vol. 8, no. 4, 2015, doi: 10.1007/s12159-015-0122-7.
\bibitem{NASAchecks} W. J. Broad, "NASA checks EBay for obsolete parts / Electronic gear monitoring shuttle uses outdated chips", SFGATE, May 12, 2002. [Online]. Available: https://www.sfgate.com/news/article/NASA-checks-EBay-for-obsolete-parts-Electronic-2837300.php. Accessed: Sep. 26, 2026.
\bibitem{Rochester} Siemens Mobility, Inc. and Rochester Electronics, LLC, “Siemens Mobility, Inc. and Rochester Electronics, LLC Form Strategic Collaboration”, Rochester Electronics, 2022. [Online]. Available: https://www.rocelec.com/news/siemens-mobility-inc-and-rochester. Accessed: Oct. 26, 2026.
\bibitem{Oke} E. A. Oke and H. Potgieter, “Discarded e-waste/printed circuit boards: A review of their recent methods of disassembly, sorting and environmental implications”, Journal of Material Cycles and Waste Management, vol. 26, pp. 1277–1293, 2024, doi: 10.1007/s10163-024-01917-7.
\bibitem{Stoddard} N. Stoddard, L. Paterson, M. Schaffer, T. Etheridge, N. Mathur, K. Morris, L. Laurin, and A. Ncube, “Towards sustainable electronics: Exploring IC reuse for circular economy transformation”, in Proc. Electronics Goes Green 2024+ (EGG), Berlin, Germany, 2024. [Online]. doi: 10.23919/EGG62010.2024.10631235.
\bibitem{Puttero} S. Puttero, A. Nassehi, E. Verna, G. Genta, and M. Galetto, "Automatic object detection for disassembly and recycling of electronic board components", Procedia CIRP, vol. 127, pp. 206–211, 2024. doi: 10.1016/j.procir.2024.07.036.
\bibitem{Lu} Y. Lu, B. Yang, Y. Gao, and Z. Xu, "An automatic sorting system for electronic components detached from waste printed circuit boards", Waste Management, vol. 137, pp. 1–8, 2022. doi: 10.1016/j.wasman.2021.10.016.
\bibitem{Soomro} I. A. Soomro, A. Ahmad, and R. H. Raza, "Printed circuit board identification using deep convolutional neural networks to facilitate recycling", Resources, Conservation and Recycling, vol. 177, p. 105963, 2022. doi: 10.1016/j.resconrec.2021.105963.
\bibitem{Sharma} H. Sharma and H. Kumar, "A computer vision-based system for real-time component identification from waste printed circuit boards", Journal of Environmental Management, vol. 351, p. 119779, 2024. doi: 10.1016/j.jenvman.2023.119779.
\bibitem{Giannikos} P. Giannikos, L. Papakostas, E. Katralis, P. Mavridis, G. Chryssinas, M. Inglezou, N. Panagopoulos, A. Porichis, A. Mastrogeorgiou, and P. Chatzakos, "An integrated system for WEEE sorting employing X-ray imaging, AI-based object detection and segmentation, and delta robot manipulation", in 2025 IEEE/ASME International Conference on Advanced Intelligent Mechatronics (AIM), Jul. 2025, pp. 1–8. doi: 10.1109/aim64088.2025.11175846.
\bibitem{Rapolti} L. Rapolti, H. Rodica, L. Grindei, M. Purcar, F. Dragan, R. Copîndean, and R. Reman, "Experimental stand for sorting components dismantled from printed circuit boards", Minerals, vol. 11, p. 1292, 2021. doi: 10.3390/min11111292.
\bibitem{rapidfuzz} M. Bachmann, ``RapidFuzz'', Zenodo, 2026. [Online]. Available: https://doi.org/10.5281/zenodo.5228985
\bibitem{UR5e} Universal Robots, UR5e Technical Specifications (E‑Series). Universal Robots, Odense, Denmark, [Online]. Available: \url{https://www.universal-robots.com/media/1807465/ur5e_e-series_datasheets_web.pdf}. [Accessed: 7-Oct-2026].
\bibitem{VG10} OnRobot, VG10 Gripper Datasheet, v2.6. OnRobot, Lyngby, Denmark, [Online]. Available: \url{https://onrobot.com/storage/datasheets/vg10/datasheet_vg10_v2.6_en.pdf}. [Accessed: 7-Oct-2026]
\bibitem{Macenski} S. Macenski, T. Foote, B. Gerkey, C. Lalancette, and W. Woodall, “Robot Operating System 2: Design, architecture, and uses in the wild”, Science Robotics, vol. 7, no. 66, May 2022.
\bibitem{Chitta} S. Chitta et al., “ros\_control: A generic and simple control framework for ROS”, Journal of Open Source Software, vol. 2, no. 20, p. 456, 2017.
\bibitem{UR} Universal Robots, “Universal\_Robots\_ROS2\_Driver”, GitHub repository. [Online]. Available: \url{https://github.com/UniversalRobots/Universal\_Robots\_ROS2\_Driver}. [Accessed: 8-Oct-2026].
\bibitem{Coleman} D. Coleman, I. Sucan, S. Chitta, and N. Correll, “Reducing the Barrier to Entry of Complex Robotic Software: a MoveIt! Case Study”, arXiv preprint arXiv:1404.3785, 2014.
\bibitem{roboflow} B. Dwyer, J. Nelson, \textit{et al.}, ``Roboflow'', version X.X, 2026. [Software]. Available: https://roboflow.com.
\bibitem{yolo26} G. Jocher, J. Qiu, M. Liu, S. Lyu, F. C. Akyon, and M. E. Kalfaoglu, “Ultralytics YOLO26: Unified Real-Time End-to-End Vision Models”, arXiv preprint arXiv:2606.03748, 2026.
\bibitem{GLMOCR} S. Duan, Y. Xue, W. Wang, Z. Su, H. Liu, S. Yang, G. Gan, G. Wang, Z. Wang, S. Yan, D. Jin, Y. Zhang, G. Wen, Y. Wang, Y. Zhang, X. Zhang, W. Hong, Y. Cen, D. Yin, B. Chen, W. Yu, X. Gu, and J. Tang, “GLM-OCR Technical Report”, arXiv preprint arXiv:2603.10910, 2026.
\bibitem{Colledanchise} M. Colledanchise and P. Ögren, "Behavior Trees in Robotics and AI: An Introduction", Boca Raton, FL, USA: CRC Press, 2018. doi: 10.1201/9780429489105.
\bibitem{Faconti} D. Faconti, “BehaviorTree.CPP: A C++ library to develop reactive Behavior Trees”, 2018. [Online]. Available: github.com. [Accessed: Oct. 8, 2026]
\bibitem{Hartley} R. I. Hartley and A. Zisserman, "Multiple View Geometry in Computer Vision", 2nd ed. Cambridge, UK: Cambridge University Press, 2004.
\bibitem{Bradski} G. Bradski, "The OpenCV Library", Dr. Dobb's Journal of Software Tools, Bd. 25, Nr. 11, S. 120–125, Nov. 2000.
\bibitem{digitec project} T. Geger, D. Briechle, and A. Rausch, "Bots and Blocks: Presenting a project-based approach for robotics education", arXiv:2603.14529 [cs.RO], Mar. 2026.
\end{thebibliography}
\end{document}